%% file: 0-sigconf.tex
\documentclass[sigconf]{acmart}
\AtBeginDocument{%
  }

\copyrightyear{2027}
\acmYear{2027}
\setcopyright{cc}
\setcctype{by}
\acmConference[KDD '27]{33rd ACM SIGKDD Conference on Knowledge Discovery and Data Mining}{August 01--05, 2027}{San Jose, United States}
\acmBooktitle{Proceedings of the 33rd ACM SIGKDD Conference on Knowledge Discovery and Data Mining V.1 (KDD '27), August 01--05, 2027, San Jose, CA, USA}
\acmDOI{10.1145/3862868.3871194}
\acmISBN{979-8-4007-3134-1/2027/08}

\usepackage{multirow}
\usepackage{subcaption}
\usepackage{algorithm}
\usepackage{algorithmic}

\ccsdesc[500]{Computing methodologies~Artificial intelligence}

\keywords{Table Understanding, Cell Ordering, Adaptive Serialization}

\begin{document}

\title{TableOrder: Rethinking Cell Ordering for Table Understanding in Large Language Models}
\author{Yujie Tian}
\orcid{0009-0006-0098-8428}
\affiliation{%
  \institution{Hefei University of Technology}
  \city{Hefei}
  \country{China}}
  \email{yujiet@mail.hfut.edu.cn}

\author{Kun Zhang}
\orcid{0000-0002-0743-9003}
\authornote{Kun Zhang is the corresponding author.}
\affiliation{%
  \institution{Hefei University of Technology}
  \city{Hefei}
  \country{China}}
  \email{zhang1028kun@gmail.com}

\author{Yuxuan Zhang}
\orcid{0009-0004-4059-4381}
\affiliation{%
  \institution{Hefei University of Technology}
  \city{Hefei}
  \state{Anhui}
  \country{China}}
  \email{zyx@mail.hfut.edu.cn}

\author{Qiuyu Li}
\orcid{0009-0009-6611-1313}
\affiliation{%
  \institution{Hefei University of Technology}
  \city{Hefei}
  \country{China}}
  \email{liqiuyu816@gmail.com}

\author{Le Wu}
\orcid{0000-0003-4556-0581}
\affiliation{%
  \institution{Hefei University of Technology}
  \department{China and Institute of Dataspace,}
  \institution{Hefei Comprehensive National Science Center}
  \city{Hefei}
  \country{China}}
  \email{lewu.ustc@gmail.com}

\author{Richang Hong}
\orcid{0000-0001-5461-3986}
\affiliation{%
  \institution{Hefei University of Technology}
  \city{Hefei}
  \country{China}}
  \email{hongrc.hfut@gmail.com}

\renewcommand{\shortauthors}{Yujie Tian, Kun Zhang, Yuxuan Zhang, Qiuyu Li, Le Wu, and Richang Hong}
\newcommand{\name}{\textit{TableOrder}}
\input{1-Abstract}
\maketitle
\newcommand\kddavailabilityurl{https://github.com/Yujie6643/TableOrder}
\ifdefempty{\kddavailabilityurl}{}{
\begingroup\small\noindent\raggedright\textbf{Resource Availability:}\\
The source code of this paper has been made publicly available at \url{\kddavailabilityurl}.
\endgroup
}

\input{2-Introduction}


\input{3.5-Demo}

\input{4-Framework}

\input{5-Experiments}

\input{6-Related_work}

\input{7-Conclusion}

\begin{acks}
This research was partially supported by grants from the National Natural Science Foundation of China (Grant No. 72188101, 62376086, U23B2031), and the Fundamental Research Funds for the Central Universities of China (No. JZ2025HGTG0289). The computation is completed on the HPC Platform of Hefei University of Technology.
\end{acks}
\newpage
\bibliographystyle{ACM-Reference-Format}
\bibliography{sample-base}

\appendix
\input{8-Appendix}

\end{document}

%% file: 1-Abstract.tex
\begin{abstract}
Tables organize information through two-dimensional row-column structures, whereas large language models (LLMs) process one-dimensional token sequences. Consequently, to make two-di\-men\-sional tables compatible with the sequential input requirements of LLMs, existing table understanding methods typically linearize them using predefined serialization strategies. However, direct full-table serialization may disperse structurally related cells and their headers across long sequences, while a single fixed cell order may fail to generalize across tables with diverse structural characteristics. To systematically investigate the impact of cell traversal orders, we conduct controlled experiments with five representative ordering strategies across five table spatial reasoning tasks. The results show that cell order substantially affects model performance, different tasks exhibit distinct order preferences, and no single traversal order consistently performs best. Motivated by these findings, we propose \name, a unified framework that preserves local table structures and constructs input-adaptive cell-order representations.  
Specifically, \name~first introduces Structure-Preserving Table Blocking (SPTB), which organizes long tables into header-aware local blocks, bringing structurally related cells and their corresponding headers into more explicit local contexts. Based on SPTB, \name~develops Sparse Order Fusion Attention (SOFA), a shared-and-routed order selection mechanism that adaptively combines multiple traversal orders to learn data-specific cell order patterns. In addition, \name~adopts a two-stage learning strategy that first builds a stable table-understanding prior with a fixed cell order and then activates SOFA for adaptive exploration. Experiments on four public datasets with three LLM backbones demonstrate the overall effectiveness of \name~compared with fixed serialization strategies across multiple table understanding tasks. In particular, with MiniCPM as the backbone, \name~achieves an average performance improvement of 4.02\% across all evaluated datasets.  
\end{abstract}

%% file: 2-Introduction.tex
\section{Introduction}
\label{s:introduction}


Table data is widely used in real-world scenarios such as financial statements, scientific datasets, and enterprise management systems. Unlike textual data, tables contain not only the semantic information within cells, but also structured information expressed through rows, columns, and the relative positional relationships among cells~\cite{DBLP:conf/www/TrabelsiC00H22,DBLP:conf/kdd/JiaGJYDMSLZIH023}. 
With their strong semantic understanding and reasoning
capabilities, large language models (LLMs) have been
widely applied to various downstream tasks, including
personalized recommendation~\cite{wang2025intent,wang2025multimodal}, relational reasoning~\cite{DBLP:conf/kdd/TianZLWH26}, and table understanding~\cite{wang2024chain}. 
In particular, LLMs have shown promising performance
in table question answering, fact verification, and
column type recognition.


\begin{figure}[!t]
    \centering
    \includegraphics[width=0.80\linewidth]{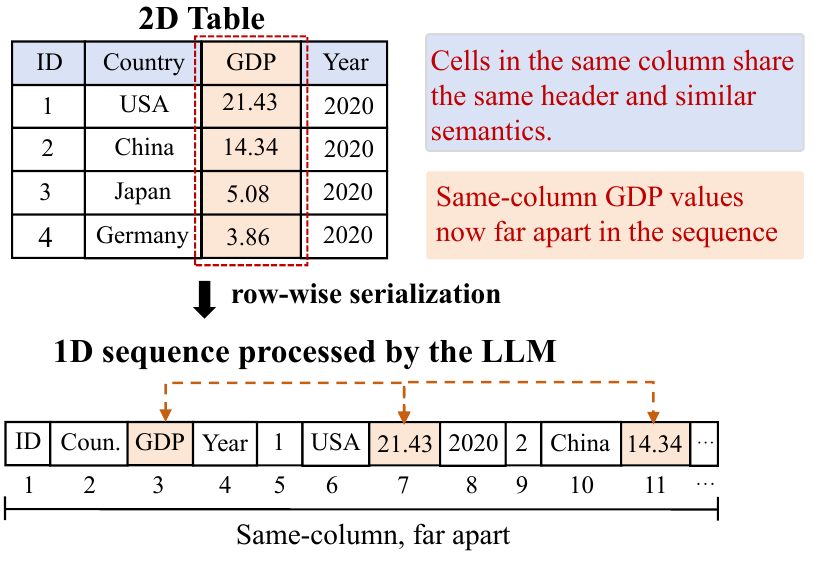}
    \caption{Illustration of structural information loss caused by row-wise table serialization.
}
        \label{fig:2d_1d_gap}
\end{figure}

A central question in applying LLMs to tables lies in how to represent two-dimensional table structures in a form that can be processed by sequential language models. Unlike traditional table understanding models that explicitly incorporate structural information, such as TAPAS~\cite{herzig2020tapas} and TaBERT~\cite{yin2020tabert}, which jointly pre-train on natural language and semi-structured tables to capture table semantics and structures, LLM-based approaches typically rely on converting tables into one-dimensional token sequences. 
Recent methods~\cite{sui2024tap4llm,zhang2024tablellama} typically linearize tables into one-dimensional sequences through row-wise flattening or formats such as Markdown and HTML. Existing studies mainly improve LLM-based table understanding from three perspectives: input representation, reasoning process, and training strategy. The first focuses on structure-aware serialization to reduce information loss~\cite{dong2024spreadsheetllm}; the second enhances complex reasoning through multi-step inference~\cite{wang2024chain}; and the third adapts LLMs to table tasks via large-scale data construction and instruction tuning~\cite{zhang2025tablellm,li2024table}. 
Although these methods improve model performance from different perspectives, they cannot avoid representing tables as linearized sequences and thus remain constrained by sequential inputs. 
As illustrated in Figure~\ref{fig:2d_1d_gap}, the original spatial proximity among cells can be weakened in the sequential representation. 
Recent studies such as 2D-TPE~\cite{li20252d} attempt to mitigate the resulting structural information loss by incorporating two-dimensional positional information into table representations. However, they do not systematically investigate how different linearization strategies affect an LLM’s perception of table structure.

\begin{figure*}[!t]
    \centering
    \includegraphics[width=0.85\linewidth]{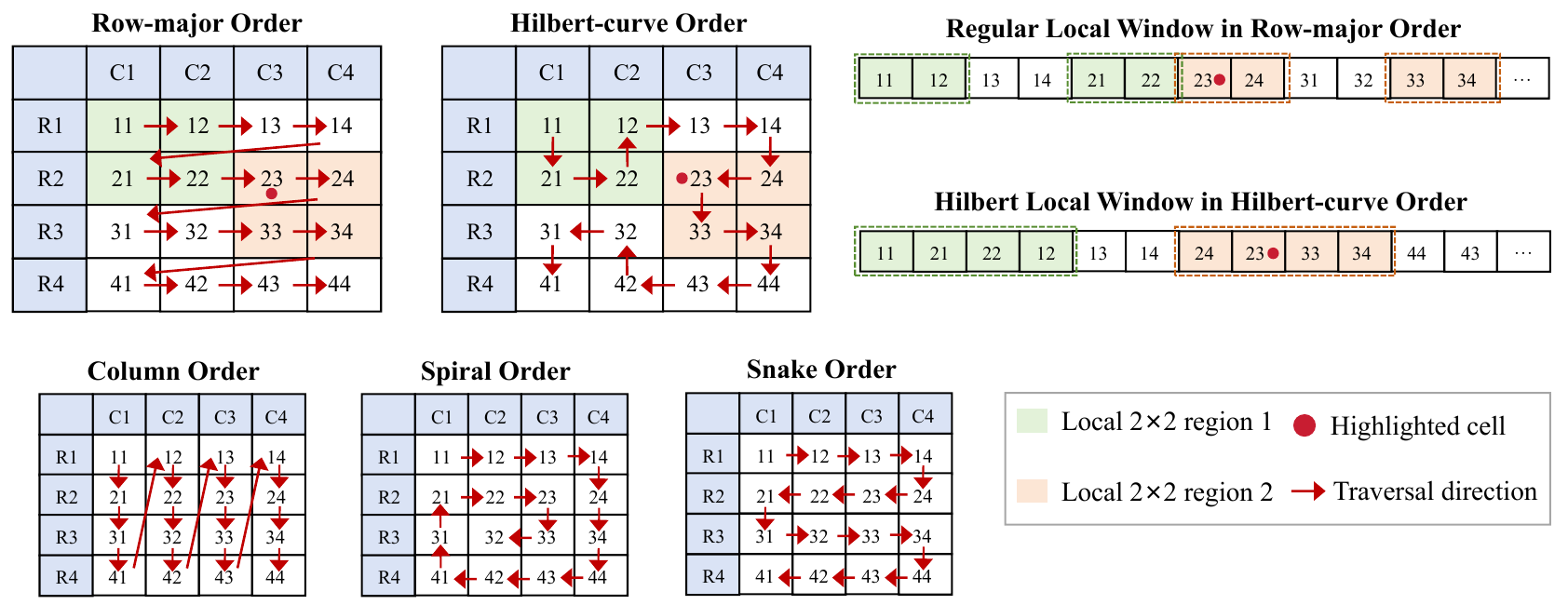}
    \caption{Illustration of five cell orders for table linearization. Different orders map the same two-dimensional table into different one-dimensional sequences, resulting in different local neighborhood structures perceived by the LLM.}
    \label{fig:ip1}
\end{figure*}

To investigate this issue, we examine table linearization from two perspectives: traversal order and table scale. 
Specifically, we examine five representative traversal strategies, including row-wise, column-wise, Hilbert, spiral, and snake traversal. 
As shown in Figure~\ref{fig:ip1}, these strategies represent different structural biases in table understanding, including row-wise dependencies, column-wise dependencies, locality-preserving spatial neighborhoods, and region-aware traversal patterns.  
To systematically analyze the effect of cell order, we design five types of controlled table spatial reasoning tasks. 
In these tasks, the model cannot rely solely on the textual semantics of cells, but must reason based on row-column positions, relative directions, and regional relationships among cells. 
The detailed task settings are presented in Section~\ref{s:demo}. 
Experimental results show that even a simple change in cell ordering strategies can lead to substantial performance differences. 
More importantly, different tasks exhibit different order preferences, and no single fixed traversal order consistently performs best. 
These results indicate that cell orders do not merely change the input format; instead, they expose different structural views of the same table to the LLM. 
Meanwhile, we further observe that increasing table size introduces another challenge for table linearization. 
As the table becomes larger, structurally related cells are increasingly separated in the one-dimensional sequence, making their local dependencies more difficult for the model to capture.   
Overall, these findings reveal two limitations of existing table linearization approaches: (1) directly serializing tables may weaken local structural information, and (2) relying on a single predefined traversal order cannot adapt to diverse structural patterns required by different tasks. 
These observations motivate us to develop a unified framework that preserves local table structures while enabling adaptive selection of cell order representations.

In this paper, we propose \name, which aims to preserve local table structures while adaptively selecting appropriate cell order representations. 
Specifically, \name~first introduces Structure-Preserving Table Blocking (SPTB), which partitions a table into several header-aware local structural units, bringing structurally related cells and their corresponding headers into closer local contexts and mitigating the dilution of structural information caused by full-table serialization. 
Based on SPTB, \name~further designs Sparse Order Fusion Attention (SOFA), which combines a shared order branch with multiple routed order branches. 
The shared order branch provides a stable structural understanding backbone, while the routed order branches dynamically select the most appropriate traversal strategy from multiple candidate orders according to the data requirements. This design allows the model to adaptively capture data-specific cell order patterns. 
In addition, \name~adopts a two-stage learning strategy to further improve training stability. In the first stage, a fixed cell order is used for training, allowing the model to first establish basic table semantic understanding and structural perception capabilities. In the second stage, SOFA is introduced to enable the model to dynamically route among multiple traversal strategies and learn more suitable order representations for different table structures.

We conduct experiments on four public datasets covering table understanding tasks such as table question answering, fact verification, and column type recognition. 
Experimental results show that \name~generally improves the average performance and obtains the competitive results on several dataset–backbone combinations. 
Specifically, \name~achieves an average improvement of 4.02\% across all datasets with MiniCPM as the backbone. 

%% file: 3.5-Demo.tex
\section{An Empirical Study of Cell Order in Table Understanding}
\label{s:demo}

LLMs process tables by converting two-dimensional structures into one-dimensional sequences, typically using row-wise serialization. However, fixed orders may weaken row-column relationships and structural dependencies. Our experiments show that different traversal orders produce substantial performance differences, motivating adaptive cell ordering strategies.

\subsection{Controlled Table Spatial Reasoning Tasks}

To systematically analyze the impact of cell order on table understanding, we construct controlled table spatial reasoning tasks, where each sample contains a two-dimensional table, a question, and an answer. The model must recover the original row-column structure from the flattened sequence and perform cell localization and reasoning. Inspired by existing row-column reasoning tasks~\cite{li20252d}, we design five tasks with increasing difficulty. Cases A--C evaluate basic localization and single-dimensional positional understanding using fixed $10 \times 10$ tables, while Cases D--E introduce multi-anchor and region-based reasoning with table sizes of $5 \times 5$, $10 \times 10$, and $20 \times 20$ to examine the impact of cell order on complex structural reasoning.

\begin{figure}[!t]
    \centering
    \includegraphics[width=1.0\linewidth]{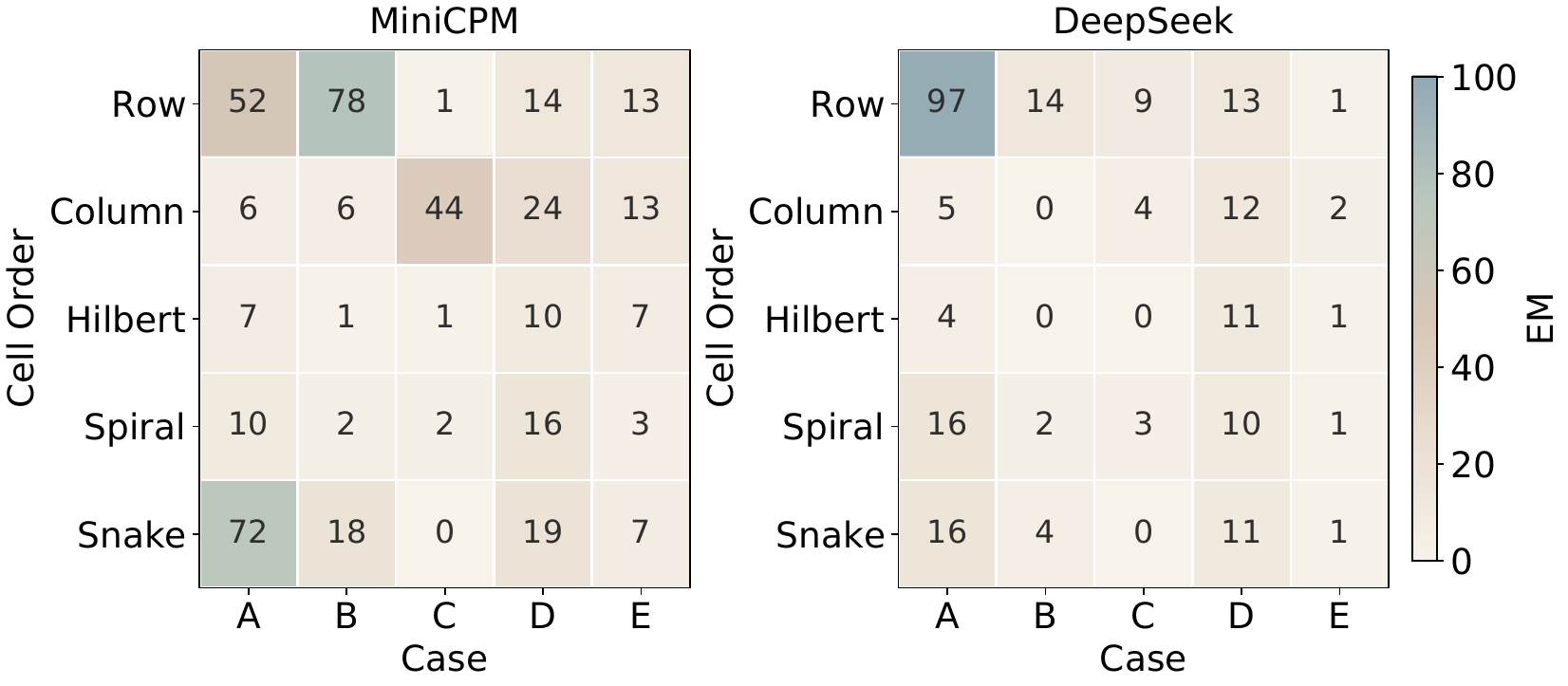}
    \caption{EM results of different cell orders on five table spatial reasoning tasks.
}
        \label{tab:cell_order_results}
\end{figure}

\begin{figure}[!t]
    \centering
    \includegraphics[width=1.0\linewidth]{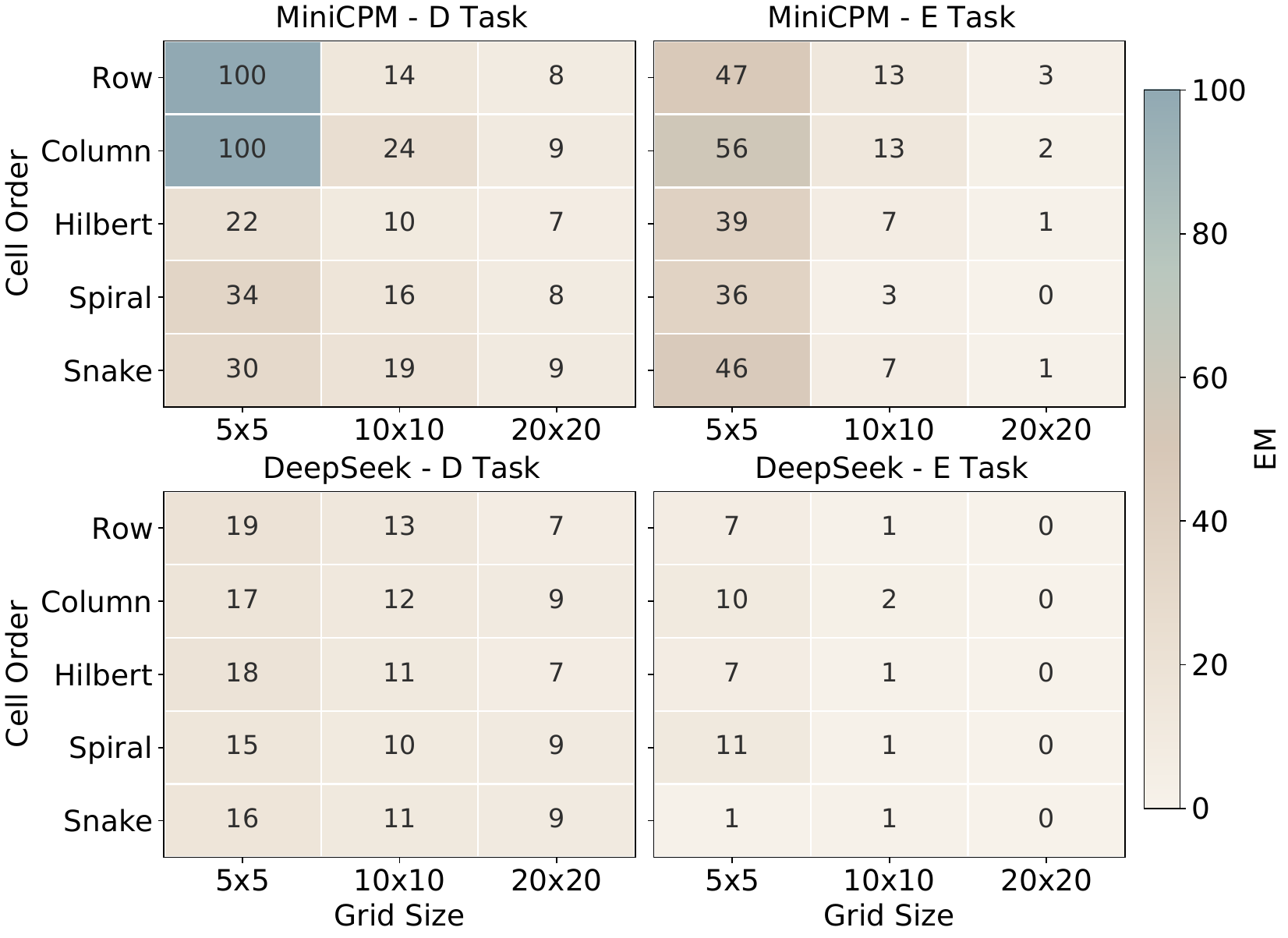}
    \caption{Performance comparison of different cell orders under varying table sizes.
}
        \label{tab:order_size_cases}
\end{figure}

\subsection{Performance Variation Across Cell Orderings}


Exact Match (EM) is used as the evaluation metric to assess whether the model can generate the completely correct answer on the test set. We investigate how cell order and table size affect table understanding while keeping the table content, question, and answer unchanged. 
As shown in Figure~\ref{tab:cell_order_results}, changing only the cell order leads to substantial performance differences, and different tasks favor different orders. No single order performs best across all tasks. For example, Snake achieves the highest EM in cell retrieval (Case A, 72\%), whereas Row performs best in row-shift reasoning (Case B, 78\%). In region reasoning (Case E), Row and Column obtain the best EM of 13.0\% on $10 \times 10$ tables. 
Figure~\ref{tab:order_size_cases} further shows that performance decreases markedly as the table size increases from $5 \times 5$ to $10 \times 10$ and $20 \times 20$. Larger tables increase the sequential distance between structurally related cells, making it more difficult for the model to recover the original row-column relationships.

These results raise two key questions. First, as the table size increases, can table partitioning organize
structurally related cells into more explicit local contexts and alleviate the structural dispersion introduced by full-table serialization? Second, given that different tasks exhibit different order preferences, can we automatically search for a more suitable cell order for a specific task?

%% file: 4-Framework.tex
\section{Technical Details of \name}
\label{s:Framework}

\begin{figure*}[!t]
    \centering
    \includegraphics[width=0.9\linewidth]{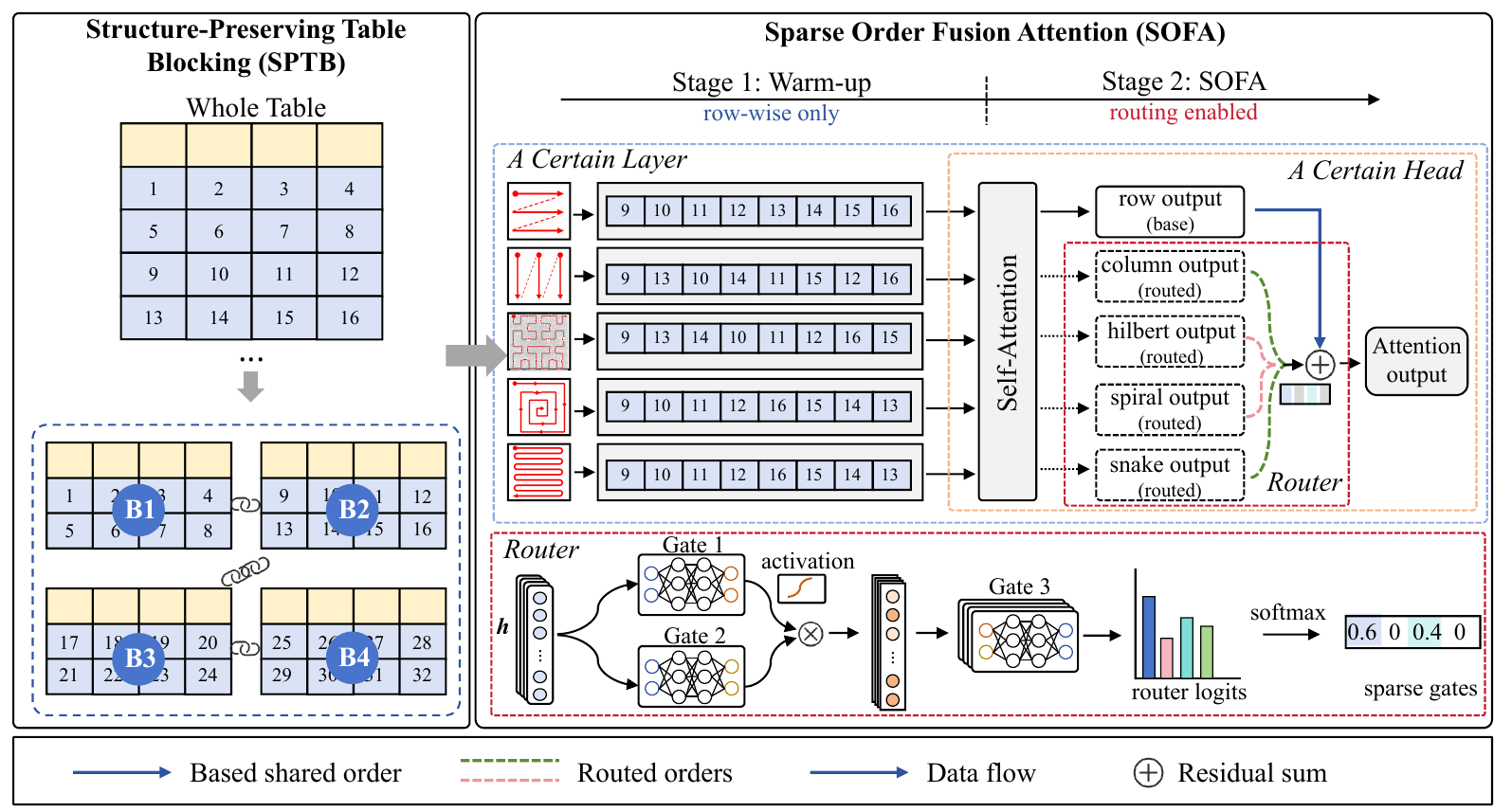}
    \caption{Overall framework of TableOrder. The model first partitions the table into header-aware local blocks. Then, SOFA generates order-aware attention representations under multiple cell traversal orders and adaptively fuses data-relevant orders with the based order representation. The framework adopts a two-stage training strategy, consisting of fixed-order warm-up and adaptive order routing.
}
    \label{fig:ip4}
\end{figure*}

In this section, we propose the \name~framework. 
\name{} first introduces Structure-Preserving Table Blocking
(SPTB), which organizes a table into header-aware local blocks, thereby making local row-column relationships more explicit within the serialized input. 
Based on this design, \name~further introduces Sparse Order Fusion Attention (SOFA), which combines a shared order branch with multiple routed order branches, enabling the model to adaptively learn data-specific cell order patterns.
In addition, \name~adopts a two-stage learning strategy. 
In the first stage, a fixed cell order is used to build a stable prior for table understanding. 
In the second stage, SOFA with adaptive exploration is introduced, allowing the model to further learn more suitable traversal strategies for different table structures. The \name~pipeline is illustrated in Figure~\ref{fig:ip4}.

\subsection{Structure-Preserving Table Blocking (SPTB)}
\label{s4.1}

The goal of a table understanding task is to generate the corresponding answer sequence given a textual instruction $A$, a table $T$, and a question $Q$. Specifically, the table consists of $n$ rows and $m$ columns, denoted as
$T=\{c_{i,j}\mid 1\leq i\leq n, 1\leq j\leq m\}$. The model input is constructed by concatenating the instruction $A$, the table $T$, and the question $Q$ into a textual input $X=\{x_1,x_2,\ldots,x_M\}$, where $M$ denotes the number of tokens in the input sequence.
However, when the entire table $T$ is directly serialized as a single sequence, structurally related cells and their corresponding headers may become widely separated as the table size increases. In such a sequence, cells belonging to the same local row-column region may be separated from their associated headers or neighboring cells, making local structural relationships more difficult to identify.

To alleviate this issue, inspired by graph partitioning methods~\cite{11365573}, we further adopt a header-aware fixed-size table partitioning strategy that divides the original table $T$ into several smaller local table blocks. Specifically, the table is first parsed into a two-dimensional array and separated into header rows and body rows. The body rows are then partitioned according to the predefined block size. Let $r_b$ and $c_b$ denote the values of block\_rows and block\_cols, respectively. For a table body with $R$ rows and $C$ columns, the number of generated blocks is:
\begin{equation}\label{eq1}
\mathbb{K}=\left\lceil \frac{R}{r_b} \right\rceil \times \left\lceil \frac{C}{c_b} \right\rceil .
\end{equation}

Thus, the original table $T$ is divided into $\mathbb{K}$ sub-table blocks:
\begin{equation}
T = \{B_1, B_2, \ldots, B_\mathbb{K}\},
\end{equation}
where each table block $B_k$ preserves both the original cell values and the corresponding header metadata. Formally, it can be represented as:
\begin{equation}
B_k=\left({c_{i,j}\mid i\in \mathcal{R}_k,\ j\in \mathcal{C}_k}, \mathcal{H}_k\right),
\end{equation}
where $\mathcal{R}_k$ and $\mathcal{C}_k$ denote the row and column index sets of the $k$-th table block, respectively, and $\mathcal{H}_k$ denotes the header metadata associated with the corresponding rows and columns. In practice, each block retains the corresponding headers and is serialized with structural metadata such as block identifiers and row information. Finally, all serialized blocks are concatenated in their original order to form a single input sequence for the LLM. Although the complete table remains in the input, the block-wise organization provides more explicit local structural boundaries and associates each block with its corresponding header metadata. The overall SPTB procedure is summarized in Algorithm~\ref{alg:sptb}, and the corresponding experiments on different table-blocking configurations are presented in Section~\ref{sec:C3} and Section~\ref{sec:C31}.

\subsection{Sparse Order Fusion Attention (SOFA)}
\label{s4.2}

After table partitioning, the model encodes the resulting table blocks in their original structural order. Specifically, the $\mathbb{K}$ table blocks $\{B_1,B_2,\ldots,B_\mathbb{K}\}$ are sequentially concatenated with the textual instruction $A$ and the question $Q$ to form the input sequence:
\begin{equation}
X=\{x_1,x_2,\ldots,x_M\},
\end{equation}
where $X$ denotes the serialized input sequence after table partitioning, $x_t$ denotes the $t$-th token in the input sequence, and $M$ denotes the total number of tokens. Compared with flat full-table serialization, the block-organized input provides explicit local structural units while retaining the complete table content. By associating each block with its corresponding header metadata, the model can better capture local row-column relationships and hierarchical header information.


\subsubsection{Order-aware Attention for a Single Cell Order}

Given the input sequence $X$, the model first computes the query, key, and value representations for the $l$-th Transformer layer and the $h$-th attention head:

\begin{equation}
\mathbf{Q}^{l,h}
=
\mathbf{H}^{l}\mathbf{W}_{Q}^{l,h},
\quad
\mathbf{K}^{l,h}
=
\mathbf{H}^{l}\mathbf{W}_{K}^{l,h},
\quad
\mathbf{V}^{l,h}
=
\mathbf{H}^{l}\mathbf{W}_{V}^{l,h}.
\end{equation}

Given a cell traversal order $\pi$, we construct the corresponding token-level permutation $\sigma^{\pi}$ and reorder the Q/K/V representations accordingly. For cells containing multiple tokens, the relative order of tokens within each cell is preserved. 
RoPE is then applied to the reordered query and key representations, followed by causal attention under the new sequence order:
\begin{equation}
\left(\mathbf{Q}^{l,h,\pi},
\mathbf{K}^{l,h,\pi},
\mathbf{V}^{l,h,\pi}
\right)=\mathcal{P}_{\pi}
\left(\mathbf{Q}^{l,h},
\mathbf{K}^{l,h},
\mathbf{V}^{l,h}
\right),
\end{equation}

\begin{equation}
\widehat{\mathbf{O}}^{l,h,\pi}
=
\operatorname{Attn}
\left(
\mathbf{Q}^{l,h,\pi},
\mathbf{K}^{l,h,\pi},
\mathbf{V}^{l,h,\pi}
\right),
\end{equation}
where $\mathcal{P}_{\pi}(\cdot)$ denotes the sequence permutation induced by cell order $\pi$, and $\operatorname{Attn}(\cdot)$ represents the standard self-attention operation with rotary positional embeddings and a causal mask. 
In other words, the set of preceding tokens visible to a token varies across traversal orders, thereby exposing different sequential structural views of the same table. 
After attention computation, the output is mapped back to the original token alignment using the inverse permutation:
\begin{equation}
\mathbf{O}^{l,h,\pi}
=
\mathcal{P}_{\pi}^{-1}
\left(
\widehat{\mathbf{O}}^{l,h,\pi}
\right).
\end{equation}

The order-specific attention output is subsequently mapped back to the original row-wise sequence using the inverse permutation $\mathcal{P}_{\pi}^{-1}$, ensuring that the outputs obtained under different cell orders are positionally aligned for subsequent fusion.  
We denote the $t$-th token representation in 
$\mathbf{O}^{l,h,\pi}$ as
$\mathbf{o}_{t}^{l,h,\pi}
=
\mathbf{O}^{l,h,\pi}[t,:]$,
where
$\mathbf{O}^{l,h,\pi}\in\mathbb{R}^{M\times d_h}$
and
$\mathbf{o}_{t}^{l,h,\pi}\in\mathbb{R}^{d_h}$.

\subsubsection{Mixture of Shared and Routed Cell Orders}

After computing the order-specific attention output
$\mathbf{O}^{l,h,\pi}$ and restoring it to the original token alignment, SOFA combines a fixed shared-order branch with a small number of dynamically selected routed-order branches. Since the outputs of all order branches have been mapped back to the same token alignment, they
can be directly fused at the token and attention-head levels.

Specifically, we use a fixed cell order $\pi_s$ as the shared order to provide a stable base attention representation, while the remaining orders form the routed-order candidate set $\Pi_r$. A sparse routing
mechanism dynamically selects the Top-$K$ routed orders for each token and attention head. The fused output is formulated as
\begin{equation}
\mathbf{o}_{t}^{l,h}
=
\mathbf{o}_{t}^{l,h,\pi_s}
+
\alpha
\sum_{\pi\in\mathcal{K}_{t}^{l,h}}
g_{\pi}
\left(
\mathbf{o}_{t}^{l,h,\pi}
-
\mathbf{o}_{t}^{l,h,\pi_s}
\right),
\label{eq:order_residual_fusion}
\end{equation}
where $\mathbf{o}_{t}^{l,h,\pi_s}$ denotes the shared-order attention
output, $\mathbf{o}_{t}^{l,h,\pi}$ denotes the attention output under
routed order $\pi$. 
$\mathcal{K}_t^{l,h}$ denotes the selected routed orders for token $t$ and head $h$, and $g_\pi$ is the normalized Top-$K$ routing weight. Orders outside $\mathcal{K}_t^{l,h}$ are masked by setting $g_\pi=0$. $\alpha$ controls the contribution of the routed residual representations and is set to 0.2 based on the experimental results reported in Section~\ref{sec:aux}.  
Next, we describe the computation of the sparse gate $g_\pi$.

\subsubsection{Router-based Adaptive Order Weighting}

For the sparse gating variable $g_{\pi}$, we adaptively compute the selection score of each routed order based on the hidden state of the current token. Specifically, let $\mathbf{h}_t^h$ denote the hidden state of token $x_t$ for the $h$-th attention head. We first feed $\mathbf{h}_t^h$ into two gating projection layers. The first gating branch is followed by a SiLU activation function, while the second gating branch remains a linear transformation. The two branches are then combined through the following equation:
\begin{equation}
\mathbf{z}_t^h
=
\mathrm{SiLU}\left(\mathbf{W}_{gate_1}\mathbf{h}_t^h\right)
\odot
\left(\mathbf{W}_{gate_2}\mathbf{h}_t^h\right),
\end{equation}
where $\odot$ denotes the Hadamard product, and $\mathbf{W}_{gate_1} \in \mathbb{R}^{4d_h \times d_h} $ and $\mathbf{W}_{gate_2} \in \mathbb{R}^{4d_h \times d_h}$ denote the parameters of the two gating projection layers, respectively.
Then, the interacted representation $\mathbf{z}_t^h$ is fed into an order-specific third gating layer to compute the gating score for each routed order:
\begin{equation}
s_{\pi}
=
\mathbf{W}_{gate_3}^{\pi}\mathbf{z}_t^h,
\quad \pi\in\Pi_r,
\end{equation}
where $\mathbf{W}_{gate_3}^{\pi} \in \mathbb{R}^{4d_h}$ denotes the order-specific gating parameters corresponding to the routed order $\pi$, and $s_{\pi}$ denotes the selection score of this order.
Furthermore, the scores of all routed orders are normalized with a softmax function to obtain the corresponding routing probabilities:
\begin{equation}
\lambda_{\pi}
=
\frac{\exp(s_{\pi}/\tau)}
{\sum_{\pi'\in\Pi_r}\exp(s_{\pi'}/\tau)},
\quad \pi\in\Pi_r,
\end{equation}
where $\tau > 0$ denotes the router temperature. When $\tau < 1$, the distribution becomes sharper, while when $\tau > 1$, the distribution becomes smoother. In this paper, we set $\tau$ to 0.5. Detailed analysis is provided in Section~\ref{sec:temperature}.
Finally, we adopt a Top-$K$ sparse selection strategy, where only the $K$ routed orders with the highest routing probabilities are selected to participate in the residual fusion. The sparse gating variable $g_{\pi}$ is defined as:
\begin{equation}
\mathcal{K}_t^{l,h}
=
\operatorname{TopK}\left(\{\lambda_{\pi'} \mid \pi' \in \Pi_r\}\right),
\end{equation}

\begin{equation}
g_{\pi}
=
\begin{cases}
\dfrac{\lambda_{\pi}}
{\sum_{\pi'\in \mathcal{K}_t^{l,h}}\lambda_{\pi'}},
& \pi \in \mathcal{K}_t^{l,h}, \\
0, & \text{otherwise}.
\end{cases}
\end{equation}

For each order $\pi \in \mathcal{K}_t^{l,h}$, $g_{\pi}$ is the normalized routing weight after Top-K selection, indicating the contribution of this routed order to the residual fusion. 
For orders outside $\mathcal{K}_t^{l,h}$, $g_{\pi}=0$, meaning that they are masked out and do not participate in the computation for the current input. 
\name~computes the attention representations of all candidate orders in parallel and applies Top-$K$ sparse selection during representation fusion. Therefore, SOFA sparsely aggregates relevant order views instead of uniformly combining all candidates. Experiment~\ref{RT} validates the effectiveness of Top-$K$ routing, while Experiment~\ref{s:parameter-sensitivity} analyzes the choice of $K$.

\subsection{Curriculum for Two-stage Order Learning}
\label{s4.3}

We adopt a two-stage curriculum learning strategy to separate the learning of basic table understanding ability from the adaptive order exploration process. During the first $N$ epochs, the model is trained with the standard row-wise order, allowing it to obtain a stable initial state before dynamic order selection is introduced. Then, starting from the epoch $N$+1, the adaptive cell order selection strategy is activated, where routed orders and the corresponding sparse gating mechanism are introduced. At this stage, the model can dynamically select a suitable cell order according to the current table block and task requirements. As shown in Experiment~\ref{sec:warm}, this two-stage training strategy leads to more stable optimization and better performance than directly enabling adaptive order selection from the beginning.

\begin{table*}[!t]
\centering
\caption{Performance comparison of different methods on table understanding tasks. Best results are shown in bold, and the second-best results are underlined. $*$ denotes results directly obtained from the paper~\cite{li20252d}. ``N/A'' indicates that the corresponding baseline did not report results on this dataset. Avg. denotes the average score over the reported metrics. }
\label{tab:main_results}
\scriptsize
\resizebox{\textwidth}{!}{
\begin{tabular}{llcccccccccc}
\toprule
\multirow{2}{*}{Backbone} 
& \multirow{2}{*}{Method} 
& \multicolumn{1}{c}{\textbf{HiTab}↑} 
& \multicolumn{1}{c}{\textbf{TabFact}↑} 
& \multicolumn{4}{c}{\textbf{FeTaQA}↑} 
& \multicolumn{3}{c}{\textbf{ColType}↑}
& \multicolumn{1}{c}{\textbf{Avg.}↑} \\
\cmidrule(lr){3-3}
\cmidrule(lr){4-4}
\cmidrule(lr){5-8}
\cmidrule(lr){9-11}
\cmidrule(lr){12-12}
& 
& ACC 
& ACC 
& BLEU-4 & ROUGE-1 & ROUGE-2 & ROUGE-L
& ACC & Recall & F1
& Avg. \\
\midrule
\midrule 
\multicolumn{12}{c}{\textbf{Small-scale LLM Settings}} \\ 
\midrule
\multirow{7}{*}{Llama-3.2-1B}
& Row-wise Order    & 54.02 & 52.76 & \underline{64.00} & 64.54 & \underline{41.11} & 57.12 & 80.90 & 55.50 & 65.84 & 59.53 \\
& Column-wise Order & 45.78 & 52.13 & 63.35 & 64.17 & 40.71 & 56.90 & \underline{82.87} & \underline{56.67} & \underline{67.31} & 58.88 \\
& Hilbert Order     & 17.96 & 53.76 & 63.47 & 64.36 & 40.72 & 56.85 & 82.75 & 56.44 & 67.11 & 55.93 \\
& Spiral Order      & 11.65 & 51.65 & 63.61 & 64.33 & 40.62 & 56.98 & 82.01 & 57.87 & \textbf{67.86} & 55.18 \\
& Snake Order       & 39.86 & 50.85 & 63.28 & 64.25 & 40.22 & 56.70 & 82.49 & 55.81 & 66.58 & 57.78 \\
& 2D-TPE            & \textbf{58.24} & \underline{53.96} & 63.83 & \underline{64.79} & 41.10 & \underline{57.39} & 82.62 & \textbf{56.72} & 67.26 & \underline{60.65} \\
& \name             & \underline{57.20} & \textbf{54.66} & \textbf{64.14} & \textbf{64.99} & \textbf{41.50} & \textbf{57.84} & \textbf{85.59} & 55.89 & 66.67 & \textbf{60.94} \\

\midrule
\multirow{7}{*}{Llama-3.2-3B-Instruct}
& Row-wise Order    & 55.17 & 50.85 & \underline{65.51} & \underline{66.23} & \underline{42.96} & \underline{59.03} & 82.91 & 56.80 & 67.42 & 60.76 \\
& Column-wise Order & 49.84 & \textbf{54.35} & 65.35 & 65.88 & 42.71 & 58.58 & 82.22 & 56.94 & 67.28 & 60.35 \\
& Hilbert Order     & 26.36 & \underline{54.16} & 65.40 & 65.66 & 42.62 & 58.45 & 82.83 & \underline{57.96} & 68.20 & 57.96 \\
& Spiral Order      & 13.59 & 50.85 & 65.03 & 65.57 & 42.05 & 58.06 & \underline{84.50} & \textbf{58.31} & \textbf{69.01} & 56.33 \\
& Snake Order       & 58.92 & 52.06 & 65.08 & 65.69 & 42.20 & 58.38 & 83.16 & 57.02 & 67.66 & \underline{61.13} \\
& 2D-TPE            & \underline{59.24} & 50.81  & 65.19 & 65.88 & 42.37 & 58.52 & 81.68 & 57.10 & 67.22 & 60.89 \\
& \name             & \textbf{68.22} & 53.73 & \textbf{65.93} & \textbf{66.78} & \textbf{43.54} & \textbf{59.49} & \textbf{84.84} & 57.34 & \underline{68.43} & \textbf{63.15} \\
\midrule
\multirow{10}{*}{MiniCPM-2B-SFT}
& Row-wise Order    & 64.25 & 52.96 & \underline{65.31} & 66.13 & 42.89 & 59.04 & 82.97 & 81.93 & 82.45 & 66.44 \\
& Column-wise Order & 15.30 & 53.36 & 64.87 & 65.52 & 41.95 & 58.22 & 81.84 & 82.67 & 82.22 & 60.66 \\
& Hilbert Order     & 26.20 & 52.44 & 65.22 & \underline{66.15} & 42.69 & \underline{59.12} & 84.94 & 81.38 & \underline{83.12} & 62.36 \\
& Spiral Order      & 13.40 & 52.68 & 64.70 & 65.81 & 42.22 & 58.51 & 82.67 & \underline{83.05} & 82.86 & 60.66 \\
& Snake Order       & 64.45 & \underline{55.17} & 65.04 & 65.93 & 42.50 & 58.71 & 83.48 & 82.36 & 82.92 & \underline{66.73} \\
& Constrained Attention* & 22.66 & N/A & 64.76 & 62.34 & 39.41 & 53.46 & 83.29 & 81.14 & 82.20 & 61.16 \\
& TABBIE*           & 62.21 & N/A & 63.17 & 61.37 & 38.50 & 52.74 & 88.07 & 80.24 & 83.98 & 66.29 \\
& M-RoPE*           & 14.39 & N/A & 64.62 & 62.46 & 39.62 & 53.65 & \underline{88.83} & 81.77 & 85.16 & 61.31 \\
& 2D-TPE            & \underline{64.79} & 52.46 & 64.94 & 65.70 & \textbf{45.36} & 58.55 & 82.00 & 81.06 & 81.53 & 66.27 \\
& \name             & \textbf{67.02} & \textbf{57.09} & \textbf{65.44} & \textbf{66.69} & \underline{43.32} & \textbf{59.67} & \textbf{91.56} & \textbf{85.47} & \textbf{88.41} & \textbf{69.41} \\

\midrule
\midrule
\multicolumn{12}{c}{\textbf{Large-scale LLM Settings}} \\ 
\midrule
DeepSeek-V4-Flash 
& DeepSeek-V4-Flash & 71.89 & 62.90 & 60.21 & 55.58 & 34.34 & 49.05 & 48.82 & 54.02 & 47.78 & 53.84 \\
Qwen-Plus
& Qwen-Plus         & 70.01 & 72.20 & 59.72 & 53.11 & 31.25 & 46.52 & 43.59 & 42.36 & 42.97 & 51.30 \\
\bottomrule
\end{tabular}
}
\end{table*}

\subsection{Training Objective}
Since the input sequence $X$ already contains the textual instruction, table block content, and question information, the language modeling loss can be directly formulated as:
\begin{equation}
\mathcal{L}_{\mathrm{llm}}
=
-\log P(Y \mid X),
\end{equation}
where $Y$ denotes the corresponding ground-truth answer sequence. This loss encourages the model to generate the correct answer based on the current table block input.

In addition, to encourage the router to make more distinct selections among different routed orders, we further introduce an entropy regularization loss to constrain the routing probability distribution. For token $x_t$ and the $h$-th attention head, let $\lambda_{t,h,\pi}$ denote the routing probability corresponding to routed order $\pi \in \Pi_r$. Its entropy is defined as:
\begin{equation}
E_t^h
=
-
\sum_{\pi\in\Pi_r}
\lambda_{t,h,\pi}
\log
\lambda_{t,h,\pi}.
\end{equation}

Based on this, the overall entropy regularization loss is formulated as:
\begin{equation}
\mathcal{L}_{\mathrm{ent}}
=
\frac{1}{M H}
\sum_{t=1}^{M}
\sum_{h=1}^{H}
E_t^h,
\end{equation}
where $M$ denotes the number of tokens in the input sequence $X$, and $H$ denotes the number of attention heads. By minimizing this entropy loss, the router is encouraged to produce a sharper routing distribution, allowing each token and each attention head to select a small number of routed orders more explicitly, rather than uniformly mixing all candidate orders. 
Finally, the overall training objective is defined as:
\begin{equation}
    \mathcal{L} = \mathcal{L}_{\mathrm{llm}}
    + \beta \mathcal{L}_{\mathrm{ent}},
\end{equation}
where $\beta$ controls the strength of entropy regularization
and is set to 0.1 in our experiments.

%% file: 5-Experiments.tex
\section{Experiments}
\label{s:Experiments}

\subsection{Experimental Setup}
\subsubsection{Evaluation Datasets}

The experiments are conducted on four table understanding datasets: HiTab~\cite{cheng2022hitab}, TabFact~\cite{chen2019tabfact}, FeTaQA~\cite{nan2022fetaqa}, and ColType~\cite{deng2022turl}. Specifically, HiTab and FeTaQA are question answering datasets, where the task is to answer questions by querying table contents. HiTab contains complex tables with multi-level header structures. TabFact is a fact verification dataset, where the task is to determine the truthfulness of an input statement based on the table content. ColType is a column type recognition dataset, where the task is to predict the semantic type of a column according to the entities or cell contents in the table. 

\subsubsection{Evaluation Metrics}
For evaluation metrics, this paper adopts task-specific metrics according to different task types. For HiTab and TabFact, accuracy (ACC) is used to measure the correctness of the model’s answers or verification results. For FeTaQA, since the answers are usually in natural language form, BLEU-4 and ROUGE are used to evaluate the textual similarity between the generated answers and the reference answers. For ColType, ACC, Recall, and F1 are adopted to comprehensively evaluate the model’s classification performance on the column type recognition task.

\subsubsection{Implementation Details}

This paper conducts experiments by fine-tuning the open-source LLM Llama-3.2-1B, Llama-3.2-3B-Instruct~\cite{touvron2023llama}, and MiniCPM-2B-SFT~\cite{hu2024minicpm}. All experiments are performed on Linux servers with two hardware configurations: one equipped with two NVIDIA RTX PRO 6000 GPUs, each with 96 GB of memory, and the other equipped with four NVIDIA RTX 5880 GPUs, each with 48 GB of memory. In the experiments, the batch size is set to 2, the learning rate is set to 2$\times$10$^{-5}$, and the maximum input length is limited to 4,096.  

\subsubsection{Baselines}
We compare \name~with five cell traversal baselines: row-wise, column-wise, Hilbert, spiral, and snake orders. We also consider several structure-aware methods: Constrained Attention, which limits table-token attention to the same row or column; TABBIE~\cite{iida2021tabbie}, which introduces row and column embeddings; M-RoPE, which decomposes positional embeddings into row, column, and cell components; and 2D-TPE~\cite{li20252d}, which explicitly models two-dimensional table positions. Finally, we include DeepSeek-V4-Flash~\cite{DBLP:journals/corr/abs-2609-19969}, a 284B-parameter MoE model with 13B activated parameters\footnote{\url{https://huggingface.co/deepseek-ai/DeepSeek-V4-Flash}}, and Qwen-Plus~\cite{bai2023qwen}, whose parameter size is undisclosed, to evaluate whether \name~remains competitive with much larger models despite using at most 3B parameters.

\subsection{Main Results}

In the main experiments, we compare \name~with different baselines under full-parameter fine-tuning, as shown in Table~\ref{tab:main_results}. Since few studies explicitly optimize cell linearization order for table understanding, we mainly adopt representative fixed traversal strategies as baselines and further compare with 2D-TPE.

The results show clear performance differences among traversal orders across table structures and tasks, indicating that no single fixed order is suitable for all scenarios. For example, Row performs well on FeTaQA, while Hilbert and Spiral remain competitive on several metrics, confirming that linearization order directly affects the modeling of row-column structures and local neighborhoods. 
2D-TPE enhances structural awareness through explicit row and column positional information, whereas \name~models tables from multiple cell orders and adaptively selects suitable order representations. As a result, \name~more flexibly captures task-specific structural patterns and generally improves performance across the four datasets.  
Moreover, large-scale LLMs such as DeepSeek-V4-Flash still underperform \name, suggesting that model scaling alone is still insufficient for modeling complex table structures.

\begin{table}[!t]
\centering
\caption{Ablation study results on SPTB and SOFA modules. Best results are shown in bold. MiniCPM is used as the backbone LLM in these experiments. The full set of metrics is provided in Table~\ref{tab:ablation1} in Appendix~\ref{A:b}.}
\label{tab:ablation}
\begin{tabular}{lccccc}
\toprule
\multirow{2}{*}{Method} 
& \textbf{HiTab}↑ 
& \textbf{TabFact}↑ 
& \textbf{FeTaQA}↑ 
& \textbf{ColType}↑ \\
\cmidrule(lr){2-2}
\cmidrule(lr){3-3}
\cmidrule(lr){4-4}
\cmidrule(lr){5-5}
& ACC 
& ACC 
& BLEU-4 
& ACC \\
\midrule
w/o SPTB    & 65.58 & 56.61 & 65.38 & 87.55 \\
w/o SOFA     & 65.71 & 55.73 & 65.10 & 86.89 \\
TableOrder   & \textbf{67.02} & \textbf{57.09} & \textbf{65.44} & \textbf{91.56} \\
\bottomrule
\end{tabular}
\end{table}

\begin{table}[!t]
\centering
\caption{Ablation study results of different Top-K routing strategies in the router. Best results are shown in bold. MiniCPM is used as the backbone LLM in these experiments. The full set of metrics is provided in Table~\ref{tab:topk1} in Appendix~\ref{A:b}.}
\label{tab:topk}
\begin{tabular}{lcccc}
\toprule
\multirow{2}{*}{TOP-K} 
& \textbf{HiTab}↑ 
& \textbf{TabFact}↑ 
& \textbf{FeTaQA}↑ 
& \textbf{ColType}↑ \\
\cmidrule(lr){2-2}
\cmidrule(lr){3-3}
\cmidrule(lr){4-4}
\cmidrule(lr){5-5}
& ACC 
& ACC 
& BLEU-4 
& ACC \\
\midrule
Top-1    & 64.55 & 54.96 & 64.74 & 87.58 \\
Top-2    & \textbf{67.02} & \textbf{57.09} & \textbf{65.44} & 89.63 \\
Top-3    & 65.56 & 54.63 & 64.58 & \textbf{91.56} \\
Top-4    & 64.55 & 53.95 & 64.88 & 86.33 \\
\bottomrule
\end{tabular}
\end{table}

\subsection{Ablation Study}

This section conducts an ablation study on \name~ by removing the SPTB module and the SOFA module. In the w/o SPTB setting, the model serializes the complete table directly; in the w/o SOFA setting, the model reverts to a fixed row-wise order. 

Results in Table~\ref{tab:ablation} show that removing SPTB reduces performance, indicating that the header-aware block organization contributes to modeling local row-column relationships and hierarchical header information. This effect is especially pronounced on HiTab, where multi-level headers make explicit associations between local table regions and their corresponding header paths particularly important.  Similarly, removing SOFA also causes a noticeable performance drop, demonstrating that a fixed order is insufficient to adapt to different table structures and task requirements. The adaptive routing can dynamically select the optimal cell order based on the input table and question, thereby enhancing the model's structural modeling capability. The full set of metrics is provided in Table~\ref{tab:ablation1} in Appendix~\ref{A:b}.

\subsection{Effect of Top-K Routing}
\label{s:parameter-sensitivity}

To analyze how the number of selected cell orders affects routing performance, we evaluate different Top-K settings.

Table~\ref{tab:topk} compares the results under different Top-K values. Top-2 achieves the best performance on HiTab, TabFact, and FeTaQA, suggesting that combining two routed orders provides useful structural complementarity. In contrast, Top-1 may provide insufficient order diversity, while increasing K beyond 2 does not consistently improve performance. Although Top-3 obtains the highest accuracy on ColType, it performs worse than Top-2 on the other three datasets. Overall, Top-2 provides the most consistent performance across tasks while retaining sparse routing. The full set of metrics is provided in Table~\ref{tab:topk1} in Appendix~\ref{A:b}.


\subsection{Analysis of Warm-up Strategy}
\label{sec:warm}

This section presents the effect of different warm-up ratios on model performance, where the warm-up percentage denotes the proportion of early training epochs that use the fixed row-wise order for preheating, while the remaining epochs enable the adaptive order learning mechanism.

As shown in Table~\ref{tab:warmup_ratio}, a 10\% warm-up achieves the best HiTab ACC of 67.02\%, suggesting that limited fixed-order training provides a useful structural prior and stabilizes optimization. Performance remains relatively stable when the warm-up ratio does not exceed 50\%, whereas larger ratios yield no consistent gains and may restrict the exploration of other cell orders. Overall, a small warm-up ratio best balances structural initialization and adaptive exploration. The full set of metrics is provided in Table~\ref{tab:warmup_ratio1} in Appendix~\ref{A:b}.


\subsection{Analysis of Learned Routing Preferences}
\label{sec:C1}

\begin{figure}[t]
\centering
\begin{subfigure}[t]{0.48\linewidth}
\centering
\includegraphics[width=\linewidth]{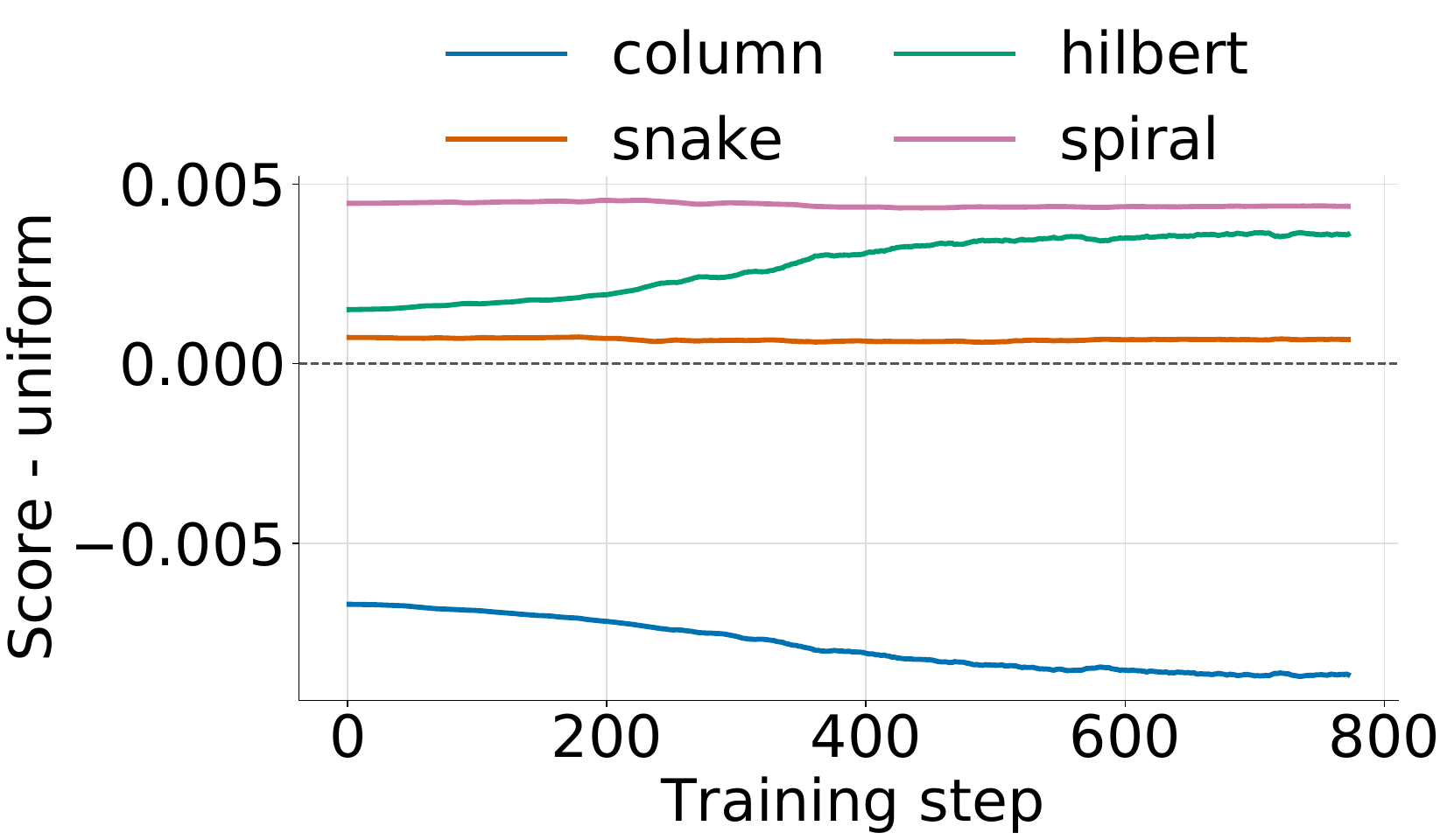}
\caption{HiTab}
\label{fig:hitab}
\end{subfigure}
\hfill
\begin{subfigure}[t]{0.48\linewidth}
\centering
\includegraphics[width=\linewidth]{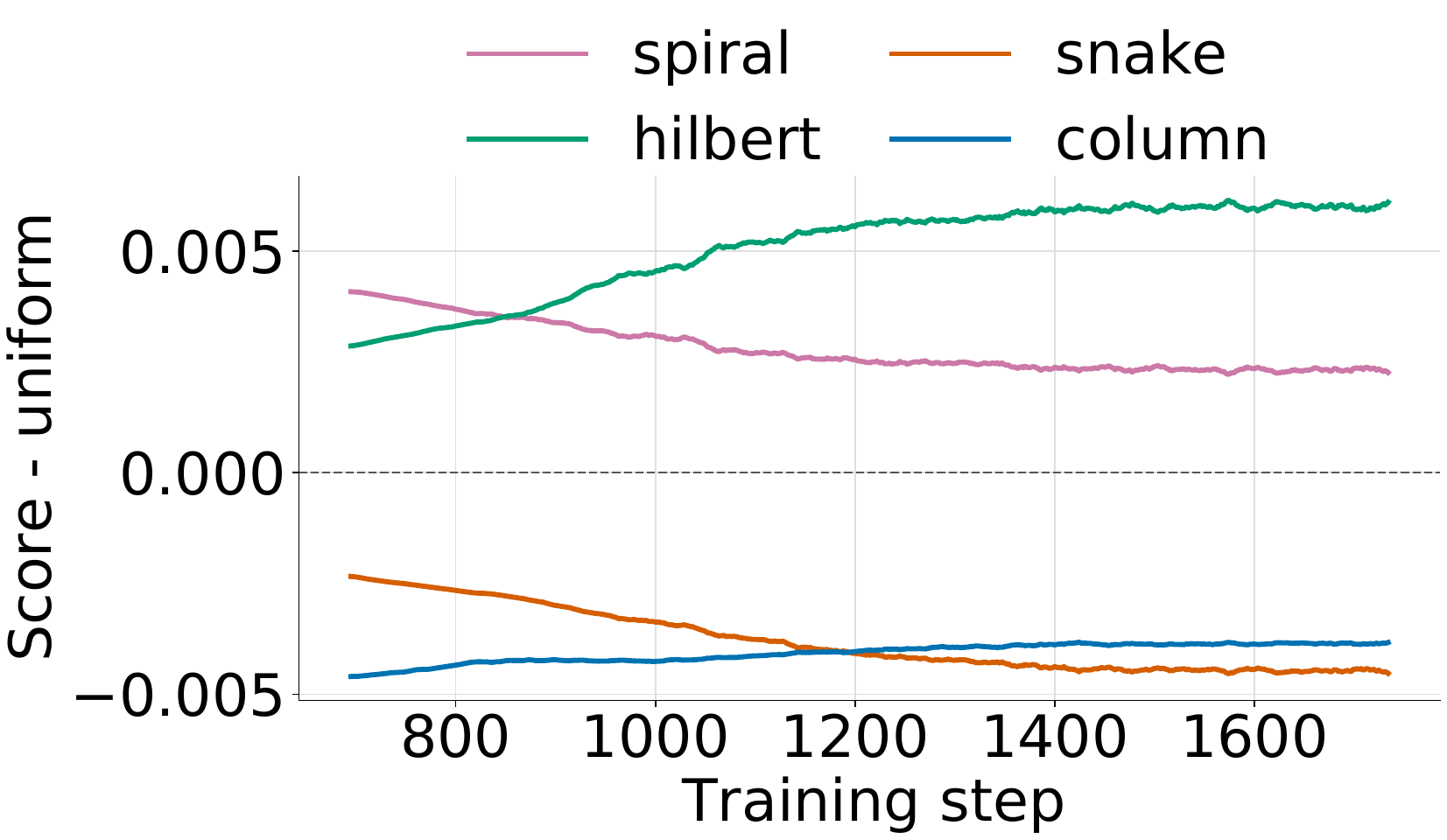}
\caption{FeTaQA}
\label{fig:fetaqa}
\end{subfigure}
\caption{Comparison of routed-score dynamics under different settings.}
\label{fig:router_score}
\end{figure}

To examine dataset-specific routing preferences, Figure~\ref{fig:router_score} visualizes the routed-score dynamics of different cell orders on HiTab and FeTaQA. The vertical axis shows each order’s deviation from the uniform baseline (0.25), where positive and negative values indicate preference and suppression, respectively.

The two datasets exhibit distinct routing patterns. On HiTab, Spiral consistently receives the highest score, while Column receives the lowest, suggesting a preference for preserving local continuity in tables with hierarchical headers and complex structures. On FeTaQA, the preference gradually shifts from Spiral to Hilbert, indicating a greater need to preserve spatial locality across table regions. These results show that no single order is optimal across datasets, supporting the adaptive order selection mechanism in \name.

\begin{table}[!t]
\centering
\caption{Effect of different warm up training ratios. MiniCPM is used as the backbone LLM in these experiments. The full set of metrics is provided in Table~\ref{tab:warmup_ratio1} in Appendix~\ref{A:b}.}
\label{tab:warmup_ratio}
\begin{tabular}{lcccc}
\toprule
\multirow{2}{*}{\textbf{warm up (\%)}} 
& \textbf{HiTab}↑ 
& \textbf{TabFact}↑
& \textbf{FeTaQA}↑ 
& \textbf{ColType}↑ \\
\cmidrule(lr){2-2} 
\cmidrule(lr){3-3} 
\cmidrule(lr){4-4} 
\cmidrule(lr){5-5}
& ACC 
& ACC 
& BLEU-4 
& ACC \\
\midrule
0     & 66.87 & 55.13 & 65.01 & \textbf{91.56} \\
10    & \textbf{67.02} & 54.25 & 65.28 & 88.71 \\
20    & 64.47 & 54.45 & 65.21 & 84.76 \\
30    & 65.40 & 54.05 & 65.11 & 87.70 \\
40    & 65.55 & \textbf{57.09} & \textbf{65.44} & 88.32 \\
50    & 65.01 & 52.73 & 64.80 & 88.79 \\
\bottomrule
\end{tabular}
\end{table}

\subsection{Effect of Table-block Dimensions on Model
Performance}
\label{sec:C3}

\begin{figure}[!t]
    \centering
    \includegraphics[width=1.0\linewidth]{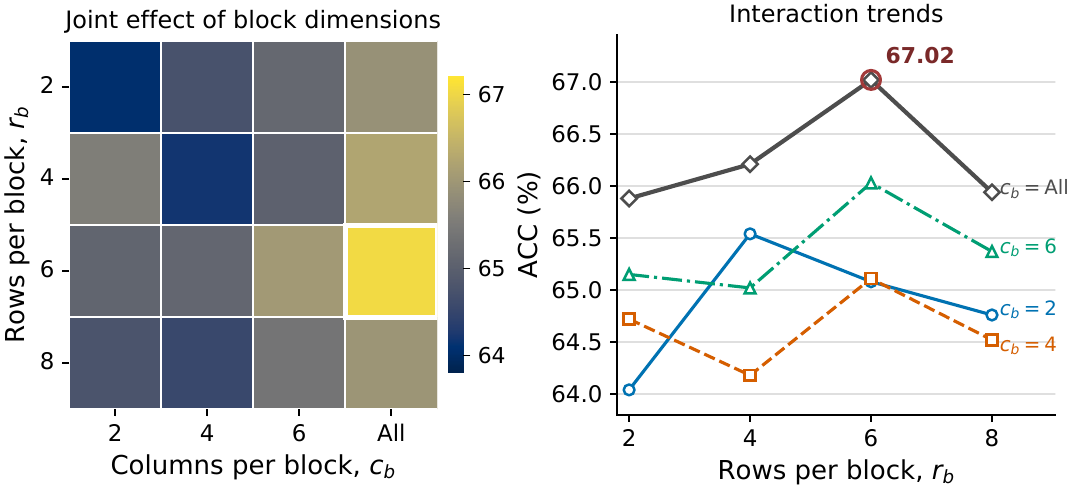}
    \caption{Effect of table-block dimensions on model performance. $c_b=\mathrm{All}$ denotes that no column-wise partitioning is applied.}
        \label{fig:block_size_ablation}
\end{figure}

We investigate the joint effect of the row-block size $r_b$ and column-block size $c_b$ on model performance. As shown in Figure~\ref{fig:block_size_ablation}, disabling column-wise partitioning ($c_b=\mathrm{All}$) consistently performs best, indicating that preserving complete rows benefits cross-column reasoning. Performance first improves and then declines as $r_b$ increases, with the best accuracy of 67.02\% achieved at $(r_b,c_b)=(6,\mathrm{All})$. This suggests that a moderate row-block size balances structural fragmentation and local input complexity.

\begin{figure}[!t]
    \centering
    \includegraphics[width=0.8\linewidth]{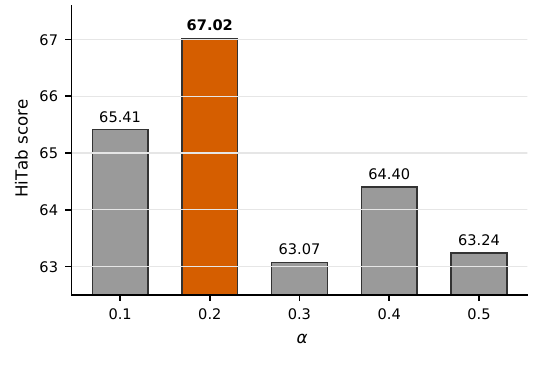}
    \caption{Effect of residual fusion weight $\alpha$ on HiTab accuracy.}
        \label{fig:aux}
\end{figure}

\subsection{Effect of Auxiliary Scale}
\label{sec:aux}

We further study the effect of the residual fusion weight $\alpha$, which controls the contribution of routed-order branches to the final attention output. As shown in Fig.~\ref{fig:aux}, the model obtains the best HiTab score when $\alpha=0.2$. Reducing the scale to $0.1$ weakens the benefit of routed-order experts, while increasing it to $0.3$--$0.5$ consistently degrades performance, suggesting that overly strong routed residuals can disturb the stable shared-order representation.

\subsection{Effect of Different Shared Base Orders}
\label{sec:C4}
To analyze the impact of the shared base order on model performance, we compare different shared base orders on the HiTab dataset. As shown in Table~\ref{tab:base_order_sensitivity}, the row-major order achieves the best performance, reaching an ACC of 67.02\%. The snake order obtains a comparable result, with only a 0.78\% drop, indicating that its continuous scanning pattern can still effectively preserve intra-row structural dependencies in tables. In contrast, column, Hilbert, and spiral orders all lead to obvious performance degradation, suggesting that HiTab is more sensitive to row-level structures and natural reading order.

More importantly, compared with directly using a single fixed order, our method achieves substantial improvements under all shared base order settings. Specifically, row, column, Hilbert, spiral, and snake orders all obtain significant gains. Especially for weaker fixed orders such as column and spiral, our method can still improve the performance to around 60\%, demonstrating that SOFA can effectively compensate for the limitations of a single traversal order.

\begin{table}[t]
\centering
\setlength{\tabcolsep}{8.5pt}  
\caption{Comparison between fixed-order baselines and our method under different shared base orders on HiTab. MiniCPM is used as the backbone LLM. $\Delta$ denotes the improvement of our method over using the same order as a standalone fixed order.}
\label{tab:base_order_sensitivity}
\begin{tabular}{lccc}
\toprule
\textbf{Shared Order} & \textbf{Fixed Order} & \textbf{TableOrder} & $\Delta$ \\
\midrule
Row     & 64.25 & \textbf{67.02} & +2.77 \\
Column  & 15.30 & 61.46 & +46.16 \\
Hilbert & 26.20 & 58.84 & +32.64 \\
Spiral  & 13.40 & 59.38 & +45.98 \\
Snake   & 64.45 & 66.24 & +1.79 \\
\bottomrule
\end{tabular}
\end{table}

%% file: 6-Related_work.tex
\section{Related Work}

\begingroup\emergencystretch=1em
\textbf{LLM-based Table Understanding.}
Table understanding tasks include question answering~\cite{wang2024revisiting}, fact verification~\cite{aly2021fact,chen2019tabfact}, and table-to-text generation~\cite{parikh2020totto}. Existing work improves performance from multiple perspectives. At the input level, methods such as TAP4LLM~\cite{sui2024tap4llm}, SpreadsheetLLM~\cite{dong2024spreadsheetllm} reduce redundancy and mitigate structural loss through improved serialization. At the reasoning level, Chain-of-Table~\cite{wang2024chain} decomposes table reasoning into multi-step processes. At the training level, TableLlama~\cite{zhang2024tablellama}, TableLLM~\cite{zhang2025tablellm}, and Table-GPT~\cite{li2024table} leverage large-scale pretraining or instruction tuning. 
Meanwhile, parameter-efficient adaptation of Transformers
has also been explored through spectral-guided low-rank
updates and adaptive mixtures of low-rank experts
for multi-task fine-tuning~\cite{DBLP:conf/acl/ZhangZCWLW25,DBLP:journals/fcsc/ZhangLHXHFLW27}. 
Despite these advances, most methods still rely on fixed linearization strategies and do not explicitly model the impact of cell ordering on structural perception.\par
\endgroup

\textbf{Order Sensitivity in Structured Inputs.}
Because LLMs process inputs sequentially, any structured data must be mapped into a linear order, leading to inherent order sensitivity. This issue has been studied in vision-language and sequence modeling domains. ARM~\cite{ren2025autoregressive} investigates scan order effects in Mamba-based models, while REOrder~\cite{kutscher2026reordering} explores multiple patch ordering strategies and learns improved permutations via search. HNA~\cite{lihilbert} further introduces Hilbert-curve-based reordering to preserve spatial locality in vision tasks. However, these methods are not directly applicable to tables, where cells encode richer multi-dimensional dependencies (row, column, header). This motivates us to study adaptive cell order modeling tailored to table structural biases. 

%% file: 7-Conclusion.tex
\section{Conclusion}
\label{s:Conclusion}

Table data is one of the most important data types in real-world applications, containing both rich textual semantics and complex row-column structural relationships.
We argue that suitable cell order is essential for table understanding task solving. 
Therefore, we propose \name, a novel adaptive cell order learning framework for LLM-based table understanding. \name~first partitions tables into local structural blocks to mitigate the dilution of local structural information in long serialized inputs, and then introduces a sparse order fusion mechanism to dynamically select data-relevant traversal orders. 
Extensive experiments on multiple table understanding benchmarks demonstrate that \name~generally improves performance over fixed-order serialization strategies and competitive structure-aware baselines.

%% file: 8-Appendix.tex
\section{Details of Experiments}
\label{A:b}
This section provides comprehensive supplementary analyses, including effect of router temperature (Appendix~\ref{sec:temperature}), effect of routing strategy (Appendix~\ref{RT}), and performance analysis by the observed number of table blocks (Appendix~\ref{sec:C31}).

\begin{algorithm}[htbp]
\caption{Structure-Preserving Table Blocking (SPTB)}
\label{alg:sptb}
\begin{algorithmic}[1]
\REQUIRE Table $T$, block size $(r_b, c_b)$, header rows $H$
\ENSURE Serialized block sequence $X$
\STATE Partition $T$ into blocks $\{B_k\}_{k=1}^{\mathbb{K}}$
\FOR{each block $B_k$}
    \STATE Generate metadata $M_k$ with spatial range
    \STATE Extract header-aware block table $T_k$
    \STATE Serialize headers with \texttt{[HEADERS]} token
    \STATE Annotate rows with \texttt{[RID]} token
    \STATE Apply structured tokenization
    \STATE Concatenate $S_k = M_k + T_k$
\ENDFOR
\STATE \textbf{return} $X = \{S_1, S_2, ..., S_\mathbb{K}\}$
\end{algorithmic}
\end{algorithm}

\begin{table*}[t]
\centering
\caption{Ablation study results on SPTB and SOFA modules. Best results are shown in bold. MiniCPM is used as the backbone LLM in these experiments.}
\label{tab:ablation1}
\scriptsize
\resizebox{\textwidth}{!}{
\begin{tabular}{lccccccccc}
\toprule
\multirow{2}{*}{Method} 
& \multicolumn{1}{c}{\textbf{HiTab}↑} 
& \multicolumn{1}{c}{\textbf{TabFact}↑} 
& \multicolumn{4}{c}{\textbf{FeTaQA}↑} 
& \multicolumn{3}{c}{\textbf{ColType}↑} \\
\cmidrule(lr){2-2}
\cmidrule(lr){3-3}
\cmidrule(lr){4-7}
\cmidrule(lr){8-10}
& ACC 
& ACC 
& BLEU-4 & ROUGE-1 & ROUGE-2 & ROUGE-L
& ACC & Recall & F1 \\
\midrule
w/o SPTB    & 65.58 & 56.61 & {65.38} & 66.42 & {43.22} & 59.45 & 87.55 & 83.91 & 85.69 \\
w/o SOFA & 65.71 & 55.73 & 65.10 & 66.28 & 42.80 & 59.27 & 86.89 & 81.94 & 84.34 \\

TableOrder        & \textbf{67.02} & \textbf{57.09} & \textbf{65.44} & \textbf{66.69} & \textbf{43.32} & \textbf{59.67} & \textbf{91.56} & \textbf{85.47} & \textbf{88.41} \\
\bottomrule
\end{tabular}
}
\end{table*}

\begin{table*}[t]
\centering
\caption{Ablation study results of different Top-K routing strategies in the router. Best results are shown in bold. MiniCPM is used as the backbone LLM in these experiments.}
\label{tab:topk1}
\scriptsize
\resizebox{\textwidth}{!}{
\begin{tabular}{lccccccccc}
\toprule
\multirow{2}{*}{TOP-K} 
& \multicolumn{1}{c}{\textbf{HiTab}↑} 
& \multicolumn{1}{c}{\textbf{TabFact}↑} 
& \multicolumn{4}{c}{\textbf{FeTaQA}↑} 
& \multicolumn{3}{c}{\textbf{ColType}↑} \\
\cmidrule(lr){2-2}
\cmidrule(lr){3-3}
\cmidrule(lr){4-7}
\cmidrule(lr){8-10}
& ACC 
& ACC 
& BLEU-4 & ROUGE-1 & ROUGE-2 & ROUGE-L
& ACC & Recall & F1 \\
\midrule
Top-1    & 64.55 & 54.96 & 64.74 & 65.79 & 42.65 & 58.81 & 87.58 & 80.44 & 83.86 \\
Top-2        & \textbf{67.02} & \textbf{57.09} & \textbf{65.44} & \textbf{66.69} & \textbf{43.32} & \textbf{59.67} & {89.63} & {84.24} & {86.85} \\
Top-3    & 65.56 & 54.63 & 64.58 & 65.73 & 42.33 & 58.82 & \textbf{91.56} & \textbf{85.47} & \textbf{88.41} \\
Top-4    & 64.55 & 53.95 & 64.88 & 65.86 & 42.51 & 58.72 & 86.33 & 83.72 & 85.00 \\
\bottomrule
\end{tabular}
}
\end{table*}

\begin{table*}[t]
\centering
\scriptsize
\caption{Effect of different warm-up training ratios. Best results are shown in bold. MiniCPM is used as the backbone LLM in these experiments.}
\label{tab:warmup_ratio1}
\resizebox{\textwidth}{!}{
\begin{tabular}{lccccccccc}
\toprule
\multirow{2}{*}{\textbf{warm up (\%)}} 
& \textbf{HiTab}↑ 
& \multicolumn{1}{c}{\textbf{TabFact}↑}
& \multicolumn{4}{c}{\textbf{FeTaQA}↑} 
& \multicolumn{3}{c}{\textbf{ColType}↑} \\
\cmidrule(lr){2-2} \cmidrule(lr){3-3} \cmidrule(lr){4-7} \cmidrule(lr){8-10}
& ACC 
& ACC 
& BLEU-4 
& ROUGE-1 
& ROUGE-2 
& ROUGE-L 
& ACC 
& Recall 
& F1 \\
\midrule
0     & 66.87 & 55.13 & 65.01 & 66.23 & 42.82 & 59.10 & \textbf{91.56} & \textbf{85.47} & \textbf{88.41} \\
10 & \textbf{67.02} & 54.25  & 65.28 & 66.44 & 43.00 & 59.28 & 88.71 & 83.50 & 86.02 \\
20 & 64.47 & 54.45  & 65.21 & 66.52 & 43.19 & 59.44 & 84.76 & 84.01 & 84.38 \\
30 & 65.40 & 54.05  & 65.11 & 66.35 & 42.99 & 59.32 & 87.70 & 84.04 & 85.83 \\
40 & 65.55 & \textbf{57.09}  & \textbf{65.44} & \textbf{66.69} & \textbf{43.32} & \textbf{59.67} & 88.32 & 84.01 & 86.11 \\
50     & 65.01 & 52.73  & 64.80 & 65.85 & 42.60 & 58.93 & 88.79 & 84.18 & 86.42 \\
\bottomrule
\end{tabular}}
\end{table*}

\begin{figure}[!t]
    \centering
    \includegraphics[width=1.0\linewidth]{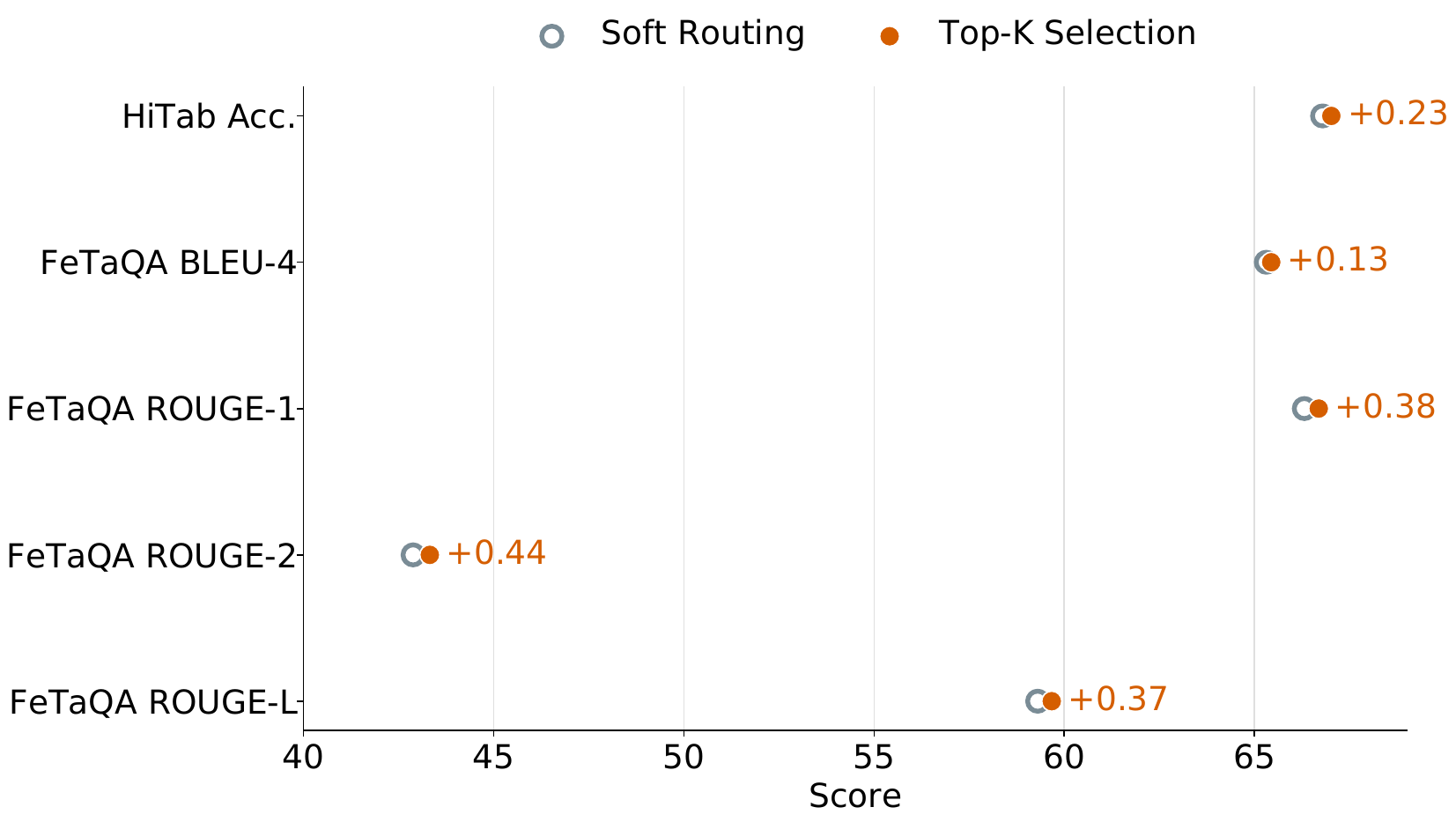}
    \caption{Performance comparison between soft routing and Top-K selection. Top-K selection achieves consistently better results across HiTab and FeTaQA, suggesting that sparse order selection is more effective than softly combining all candidate orders. 
}
        \label{fig:routing_strategy}
\end{figure}

\begin{figure}[!t]
    \centering
    \includegraphics[width=1.0\linewidth]{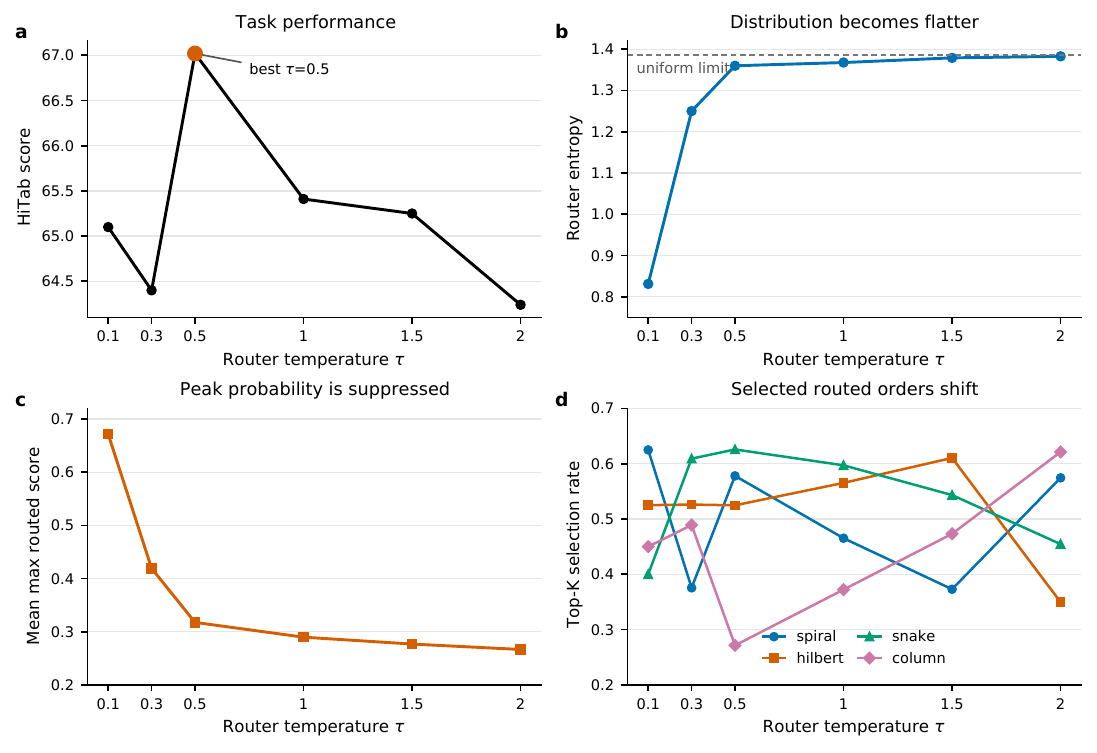}
    \caption{
Effect of router temperature on HiTab performance and order-router behavior.
(a) HiTab score under different router temperatures.
(b) Router entropy computed on table tokens; the dashed line denotes the uniform entropy limit for four routed orders.
(c) Mean maximum routed probability, measuring the sharpness of the router distribution.
(d) Top-$K$ selection rate of each routed order.
}
        \label{fig:temperature}
\end{figure}

\subsection{Effect of Router Temperature}
\label{sec:temperature}

We further analyze how the router temperature $\tau$ affects both downstream performance and order-router behavior on HiTab. As shown in Fig.~\ref{fig:temperature}(a), the model achieves the best score when $\tau=0.5$, while both lower and higher temperatures lead to inferior performance. This suggests that an intermediate temperature provides a better balance between confident routing and sufficient flexibility.

The router statistics provide a clearer explanation for this trend. When $\tau$ increases, the entropy of the routed-order distribution rises toward the uniform limit, while the mean maximum routed probability steadily decreases, as shown in Fig.~\ref{fig:temperature}(b,c). This indicates that a large temperature makes the router distribution overly smooth and weakens its ability to distinguish among different table traversal orders. In contrast, a very small temperature produces a sharper distribution, which may over-concentrate routing decisions on a few orders. Fig.~\ref{fig:temperature}(d) further shows that the Top-$K$ selection rates of different routed orders change across temperatures, confirming that $\tau$ affects not only the routing weights but also the actual selected experts. Overall, $\tau=0.5$ yields the best trade-off by preserving meaningful routing preferences without making the router either too sharp or nearly uniform.

\subsection{Effect of Routing Strategy}
\label{RT}
To analyze the influence of different routing strategies, we compare soft routing with the Top-K selection strategy. In the soft routing setting, all candidate orders are combined according to their routing probabilities. In contrast, Top-K selection only activates the most relevant orders with the highest routing scores, which encourages the model to focus on a sparse set of useful structural views.
The results are shown in Figure~\ref{fig:routing_strategy}. Overall, Top-K selection consistently outperforms soft routing across all evaluated metrics. 
These improvements indicate that simply mixing all candidate orders may introduce redundant or noisy structural information, while sparse Top-K selection can better identify the most useful traversal patterns for each input.

This result further supports the design of SOFA. Instead of uniformly relying on all cell orders, \name~benefits from selectively activating a small number of task-relevant orders, thereby achieving a better balance between structural diversity and routing sparsity.

\balance
\subsection{Performance Analysis by the Observed Number  of Table Blocks}
\label{sec:C31}

\begin{figure}[!b]
    \centering
    \includegraphics[width=1.0\linewidth]{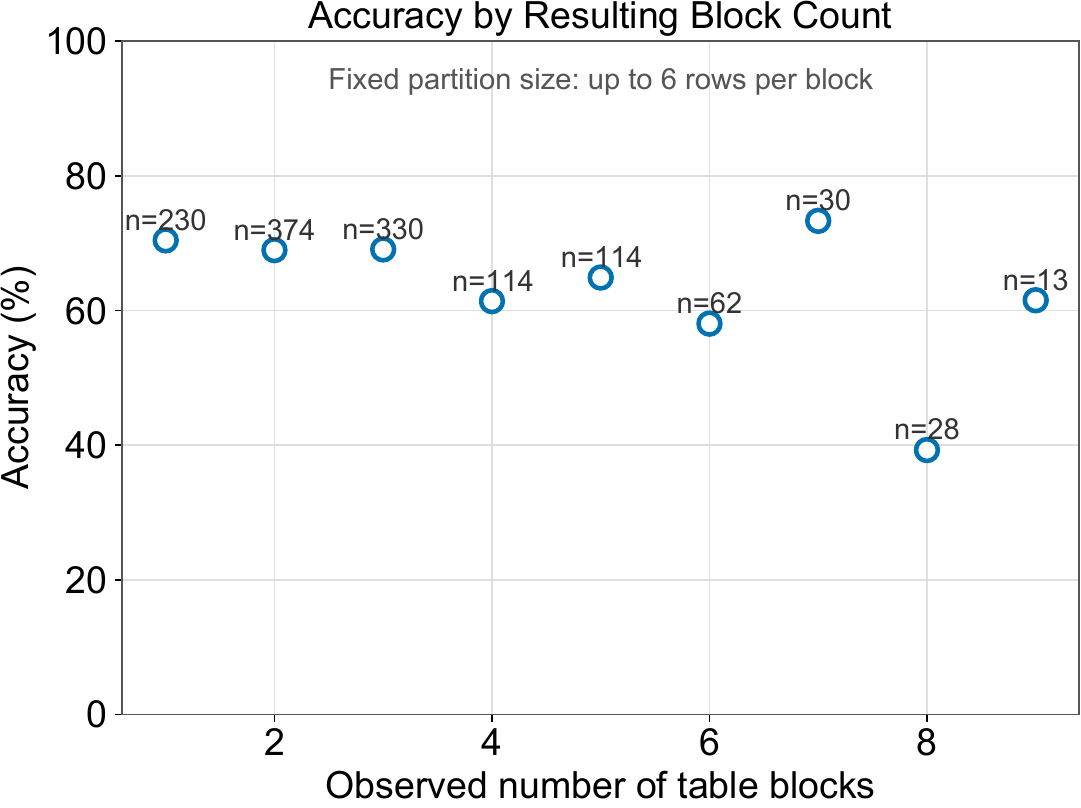}
    \caption{Accuracy grouped by the observed number of table blocks $\mathbb{K}$. The block size is fixed to six rows, while the resulting number of blocks is determined by the size of each input table.}
        \label{fig:error_block_count}
\end{figure}

The model achieves relatively stable performance on tables resulting in one to three blocks. For samples with more blocks, the accuracy fluctuates and generally decreases, reaching 58.06\% for six-block tables and 39.29\% for eight-block tables. Because a larger number of blocks generally corresponds to a larger table, this trend may reflect the combined difficulty introduced by increased table size and structural fragmentation. 

Most test samples result in one to five blocks. Therefore, the performance in this range is more representative of the model's typical operating conditions, whereas results for larger block counts should be interpreted with caution due to the smaller number of samples. Of the 1,295 examples, 1,162 yield one to five blocks. The groups with seven to nine blocks contain only 13–30 examples each. Because block count varies with table size, these comparisons do not isolate the effect of partitioning.